\documentclass[10pt,twocolumn,letterpaper]{article}

\usepackage{cvpr}      
\definecolor{cvprblue}{rgb}{0.21,0.49,0.74}

\usepackage{hyperref}

\hypersetup{
    pagebackref,
    breaklinks,
    colorlinks=true,      
    citecolor=blue,       
    linkcolor=blue,       
    allcolors=cvprblue
}

\usepackage[a4paper,margin=1.8cm]{geometry}
\usepackage{graphicx}
\usepackage{amsmath}
\usepackage{multirow}
\usepackage[table]{xcolor}
\usepackage[numbers,sort&compress]{natbib}
\definecolor{ablationheader}{RGB}{234,242,253}
\usepackage{pifont}
\usepackage{multirow}
\usepackage{tabularx}
\usepackage[table]{xcolor}
\usepackage{algorithm}
\usepackage{algpseudocode}

\algrenewcommand{\algorithmicrequire}{\textbf{Input:}}
\algrenewcommand{\algorithmicensure}{\textbf{Output:}}
\definecolor{traditionalbg}{RGB}{240,248,244}
\definecolor{learningbg}{RGB}{250,242,240}
\definecolor{oursbg}{RGB}{225,231,242}

\def\confName{CVPR}
\def\confYear{2027}

\title{Euler-LUT: Deep Unfolding with Complex Lookup Priors for Pansharpening}

\author{
Mengting Ma$^{1}$, Anqi Zhu$^{1}$,
Jiaxin Li$^{2}$, Zhaoyan Pan$^{1}$,\\
Luanbo Wan$^{1}$, Yisen Zeng$^{1}$,
Wei Zhang$^{1}$\\
$^{1}$Zhejiang University \quad
$^{2}$Chongqing University of Posts and Telecommunications\\
{\tt\small mtma@zju.edu.cn, lijiaxin203@mails.ucas.ac.cn}
}

\begin{document}
\maketitle
\begin{abstract}
Pansharpening reconstructs a high-resolution multispectral
(HR-MS) image from a panchromatic (PAN) image and a
low-resolution multispectral (LR-MS) image.
Deep unfolding methods refine image estimates through
learned priors, but adjustments to existing details and
PAN information remain implicit in feature mappings. Thus, we propose Euler-LUT, a deep unfolding network with a
context-guided complex lookup table for explicit adjustment
of candidate and PAN components.
After each data consistency update, a reconstruction
network forms a candidate image.
Queries combine local magnitude and phase relationships
with LR-MS spectral information.
A context adapter refines these queries using offsets
predicted from neighboring pixels.
The shared LUT retrieves two sets of complex coefficients
to adjust candidate and PAN components separately
through magnitude scaling and phase rotation.
Updated queries allow these adjustments to change
with the reconstruction across stages.
Periodic indexing handles the phase query boundary,
while complex-plane interpolation avoids averaging phase angles.
The resulting correction is synthesized into a real-valued
residual, then adaptively weighted at each pixel and
spectral band to refine the candidate.
Experiments on GF2, WV2, and WV3 demonstrate strong
reconstruction performance at both resolution settings.
On WV3, Euler-LUT achieves a reduced-resolution PSNR
of 32.520~dB and a full-resolution QNR of 0.957 with
148.7K parameters, fewer than the compared learning-based methods.
\end{abstract}    
\section{Introduction}
\label{sec:introduction}

Pansharpening reconstructs a high-resolution multispectral (HR-MS) image from a panchromatic (PAN) image and a low-resolution multispectral (LR-MS) image~\cite{vivone2015critical}.
HR-MS images combine spatial details and spectral information for tasks such as land-cover mapping and change detection.
PAN supplies fine spatial details, while LR-MS provides spectral information.
Although both images cover the same scene, PAN details do not always match individual spectral bands.
Pansharpening must therefore adapt these details to each band while preserving LR-MS spectral information.

\begin{figure}[t]
    \centering
    \includegraphics[width=\columnwidth]{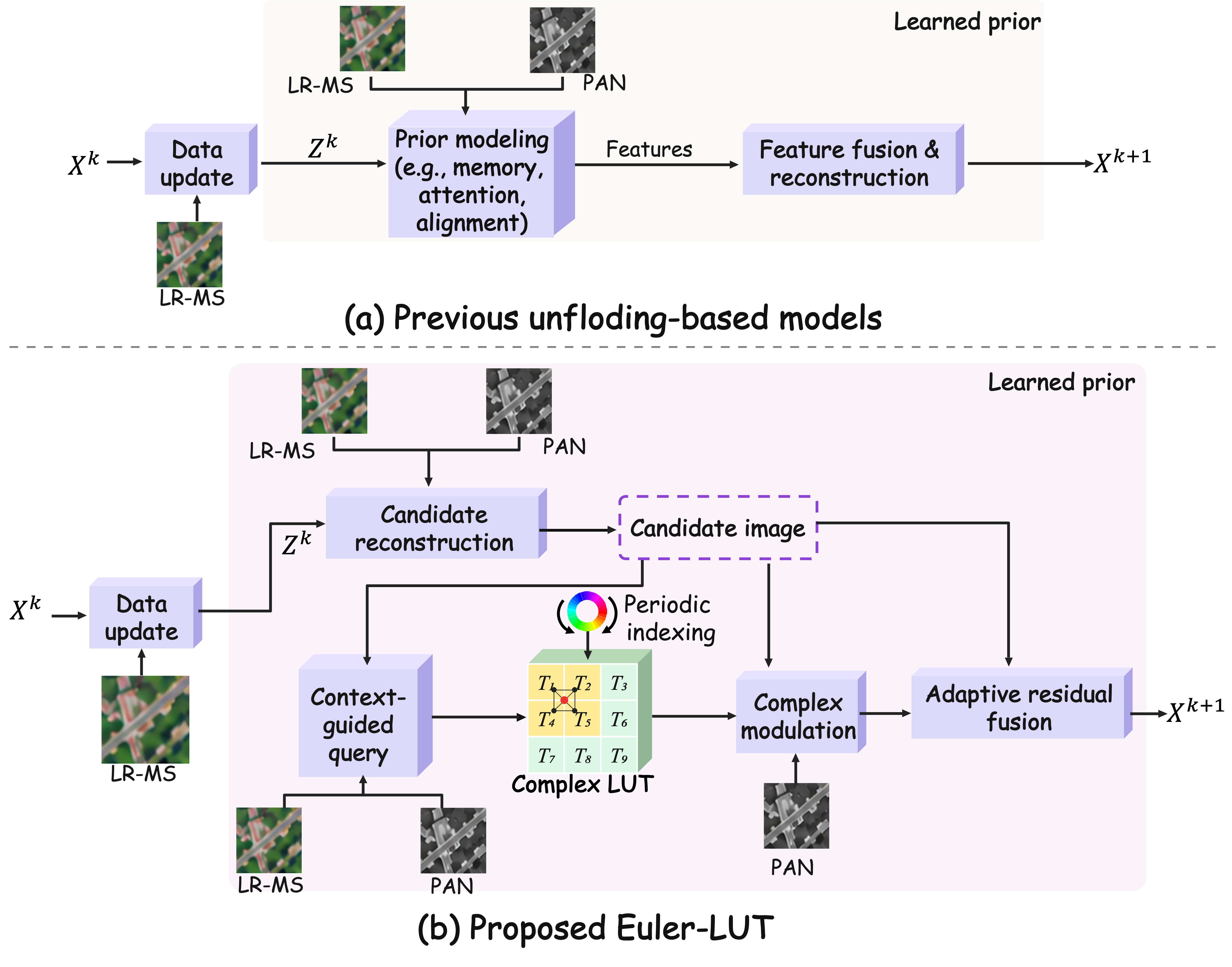}
    \caption{Comparison of learned prior updates in unfolding-based pansharpening.
    (a) Previous methods model and fuse features to reconstruct the updated image.
    (b) Euler-LUT uses an intermediate reconstruction to guide complex lookup.
    The retrieved coefficients modulate the candidate and PAN components to produce a residual, which is adaptively fused with the candidate image.}
    \label{fig:lut_comparison}
\end{figure}

Traditional component substitution methods replace spatial components with adjusted PAN information, while multiresolution analysis methods inject PAN details~\cite{aiazzi2007component,vivone2015critical}.
Their detail extraction and injection depend on predefined models whose suitability varies across scenes and spectral bands.
Data-driven methods learn fusion mappings from paired images to adapt to image content.
PNN~\cite{masi2016pansharpening} jointly processes PAN and LR-MS with a convolutional network, while PanNet~\cite{yang2017pannet} adds learned high-pass detail residuals to upsampled LR-MS.
Later methods use attention to improve spatial and spectral interactions~\cite{zhou2022panformer}.
Such input-to-output mappings do not explicitly enforce consistency with the image degradation process.
Deep unfolding incorporates this process into multistage networks that alternate between data consistency and learned prior updates~\cite{monga2021unrolling}.
MDCUN~\cite{yang2022mdcun} uses memory augmentation to retain information across stages, and LGTEUN~\cite{li2023lgteun} learns priors with a local--global transformer.
UED-Net~\cite{fang2025ued} uses progressive alignment and unfolding-associative attention for cross-modal and cross-stage interactions.
This framework allows PAN details to be adjusted as reconstruction proceeds, while maintaining consistency with LR-MS.


Data consistency alone cannot determine the missing spatial details~\cite{zhang2017denoiserprior}, so the learned prior combines PAN and spectral information to correct the current estimate.
Existing methods perform this update through feature modeling and fusion~\cite{cao2022proximalpannet}, as shown in Fig.~\ref{fig:lut_comparison}(a).
An effective update could preserve accurate details, correct inaccurate ones, and selectively integrate PAN information for each target band~\cite{duan2024canconv}.
These needs change as reconstruction proceeds.
For example, object boundaries may become clearer after several updates and require less correction, while other details remain inaccurate and need further adjustment.
The required correction also differs across bands~\cite{vivone2019robustbdsd}, since a detail recovered in one band may still be missing in another.
The current estimate therefore helps determine which details to retain, which to correct, and where PAN information is still needed.
However, existing feature mappings do not explicitly specify separate adjustments to the corresponding components of the current estimate and PAN (\textbf{Problem 1}).
Learning separate coefficients from their local relationships would make these adjustments explicit and allow them to vary with location, band, and reconstruction stage.

Lookup tables (LUTs) retrieve learned outputs from input queries~\cite{huang2024hklut,xu2025autolut} and can predict these adjustment coefficients.
SR-LUT~\cite{jo2021srlut} retrieves reconstruction outputs from pixel values, while MuLUT~\cite{li2022mulut} and ShiftLUT~\cite{zeng2026shiftlut} expand the spatial context for lookup.
Pan-LUT~\cite{cai2025panlut} learns LUTs for spectral transformation, spatial detail extraction, and output aggregation.
These approaches could be incorporated into deep unfolding, but retrieving reconstruction features still leaves detail adjustment within feature mappings.
To make these adjustments explicit, LUT outputs need to describe the changes to the current estimate and PAN separately.
Frequency-domain representations describe image components by magnitude and phase~\cite{oppenheim1981phase,jiang2021focalfrequency}, allowing their differences to be expressed through magnitude scaling and phase rotation.
LUTs could therefore return coefficients that directly adjust both components.
The queries should describe the current estimate alongside PAN and LR-MS information.
As the estimate changes, its relationship with PAN changes as well.
A shared table can then retrieve different coefficients through updated queries at each stage.
However, this requires a suitable coefficient representation and queries that reflect the current reconstruction (\textbf{Problem 2}).
Such a design would allow LUTs to adapt existing details and PAN information to the target band.

To address these problems, we propose Euler-LUT, a deep unfolding network with a context-guided complex LUT for reconstruction refinement.
Each stage generates a candidate image after the data consistency update.
As shown in Fig.~\ref{fig:lut_comparison}(b), queries combine information from the candidate image, PAN, and LR-MS.
The LUT retrieves two sets of complex coefficients for each band from their local relationships.
Through magnitude scaling and phase rotation, these coefficients explicitly adjust the correction of existing details and the integration of PAN information (\textbf{addressing Problem 1}).
To make this adjustment depend on the current reconstruction, Euler-LUT queries a shared complex LUT using LR-MS spectral information, local detail magnitudes, and the phase difference between the candidate image and PAN.
Learned offsets from a context adapter refine these queries as the candidate changes across stages.
Within this lookup, periodic indexing connects neighboring phases across the boundary, while complex-plane interpolation combines coefficients without averaging wrapped angles.
This design retrieves complex adjustment coefficients according to the current reconstruction (\textbf{addressing Problem 2}).
The resulting adjustments are synthesized into real-valued residuals that refine the candidate image through adaptive fusion.
By weighting these residuals according to location and band, the fusion controls the correction applied to produce the next reconstruction.

Our main contributions are summarized below.
\begin{itemize}
    \item We propose Euler-LUT, a deep unfolding network that learns prior updates through complex lookup. Two sets of coefficients separately adjust candidate and PAN components through magnitude scaling and phase rotation.
    
    \item We design context-guided queries that adapt a shared complex LUT to the current reconstruction. Periodic phase indexing and complex-plane interpolation handle phase wrapping, while adaptive residual fusion adjusts the correction at each location and band.
    
\item Quantitative and visual comparisons on three benchmark datasets show that Euler-LUT recovers fine spatial details while preserving spectral information. It outperforms the compared methods on most reported metrics with only 148.7K parameters on WV3.
\end{itemize}

\section{Related Work}
\label{sec:related_work}

\begin{figure*}[t]
    \centering
    \includegraphics[width=\textwidth]{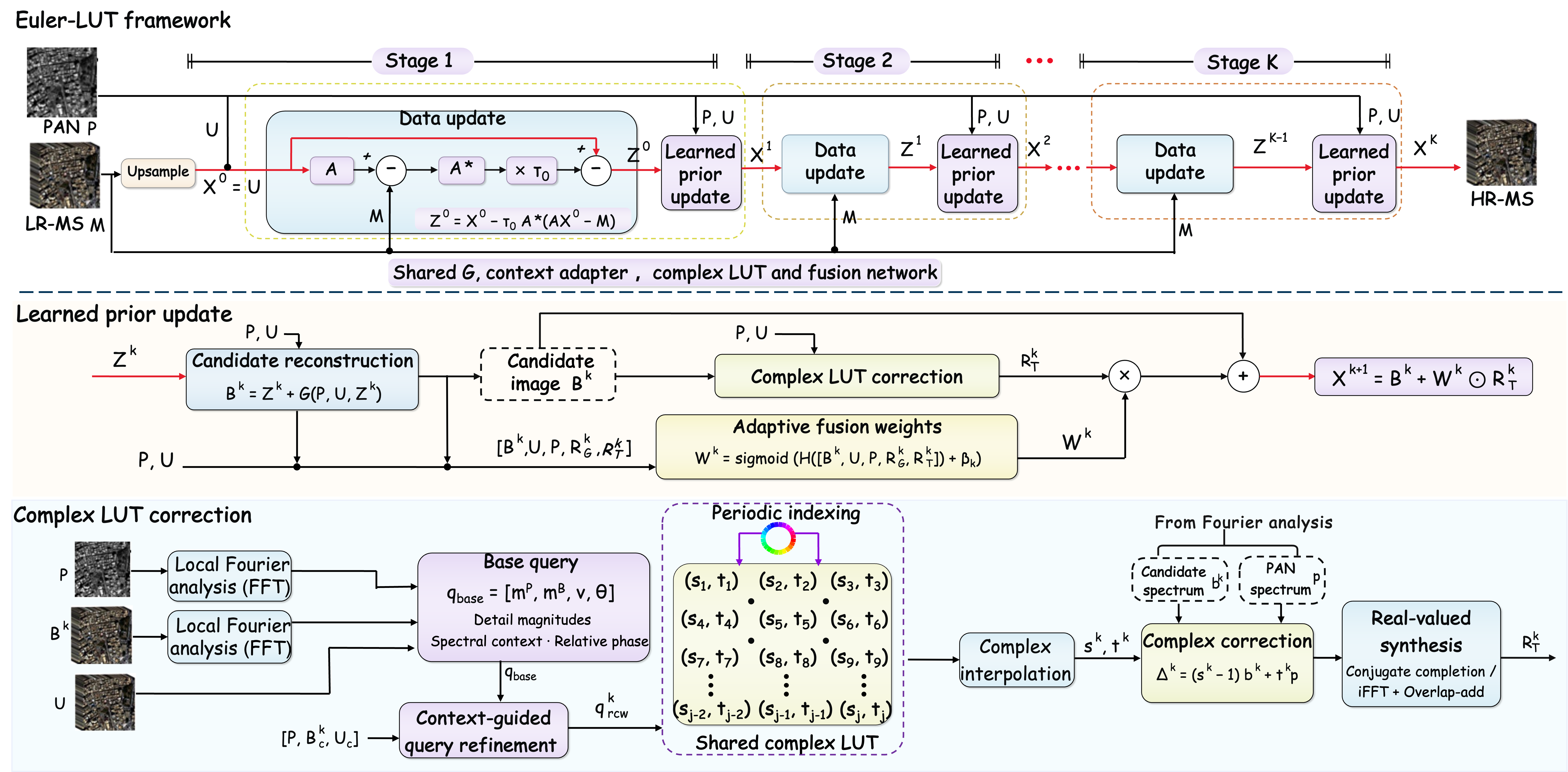}
    \caption{Overview of Euler-LUT.
    Each stage combines a data consistency update with candidate reconstruction, context-guided complex LUT correction, and adaptive residual fusion. The LUT retrieves two complex coefficients to adjust candidate and PAN components. Network and LUT parameters are shared across stages.}
    \label{fig:lut_framework}
\end{figure*}

\noindent\textbf{Pansharpening.}
DiCNN~\cite{he2019dicnn} learns detail residuals and adds them to upsampled LR-MS images.
Deep unfolding methods incorporate image degradation models into learned reconstruction.
GPPNN~\cite{xu2021gppnn} alternates between PAN and LR-MS processing blocks, while MDCUN~\cite{yang2022mdcun} retains information across stages through memory augmentation.
LGTEUN~\cite{li2023lgteun} learns priors with local--global transformers, and UED-Net~\cite{fang2025ued} introduces progressive alignment and unfolding-associative attention.
These methods reconstruct images through learned feature mappings.
Euler-LUT makes component-wise adjustment explicit by retrieving separate complex coefficients for the candidate image and PAN within each learned prior update.

\noindent\textbf{Frequency-Domain and Complex-Valued Fusion.}
HFIN~\cite{tan2024hfin} combines spatial features with global and local Fourier features.
PanComplex~\cite{luo2025pancomplex} uses complex-valued convolutions for spatial-frequency feature learning and interaction.
EDNO~\cite{zhu2026edno} introduces Euler-inspired feature interactions in a polar representation, while Li et al.~\cite{li2025quaternion} use quaternion Fourier transforms to model global interactions while preserving
dependencies across spectral channels.
These studies explore frequency-domain and complex-valued representations for fusion.
Euler-LUT incorporates magnitude scaling and phase rotation into the lookup process, retrieving separate complex coefficients to adjust candidate and PAN components.

\noindent\textbf{Learnable Lookup Tables.}
SPLUT~\cite{ma2022splut} combines cascaded and parallel tables to expand spatial context and process different input components.
ShiftLUT~\cite{zeng2026shiftlut} uses learnable spatial shifts and adaptive sampling.
Pan-LUT~\cite{cai2025panlut} learns tables for spectral transformation, spatial detail extraction, and output aggregation.
These methods use learned tables to transform and combine image information, with reconstruction driven by the retrieved outputs.
Euler-LUT instead retrieves complex coefficients conditioned on the current candidate image to adjust its components and those of PAN within each unfolding stage.

\section{Methodology}
\label{sec:method}

As shown in Fig.~\ref{fig:lut_framework}, Euler-LUT alternates data consistency and learned prior updates. After each data update, a convolutional reconstruction network produces a candidate image. Queries constructed from the candidate, PAN, and LR-MS information then retrieve two complex coefficients from a shared LUT. These coefficients adjust candidate and PAN components separately. The resulting real-valued residual is adaptively weighted and added to the candidate.

\subsection{Unfolding Framework}
\label{sec:unfolding}

Let $P\in\mathbb{R}^{H\times W}$ and $M\in\mathbb{R}^{h\times w\times C}$ denote the PAN and LR-MS images. The goal is to recover an HR-MS image $X\in\mathbb{R}^{H\times W\times C}$, where $C$ is the number of spectral bands. We initialize the reconstruction with the upsampled LR-MS image, $X^0=U=\operatorname{Bicubic}(M)$.

We measure consistency with the observed LR-MS image using
\begin{equation}
 \mathcal{D}(X;M)=\frac{1}{2}\|\mathcal{A}X-M\|_F^2,
 \label{eq:data_fidelity}
\end{equation}
where $\mathcal{A}$ degrades each spectral band independently to the LR-MS resolution. At stage $k=0,\ldots,K-1$, we reduce this discrepancy through a gradient step:
\begin{equation}
 Z^k=X^k-\tau_k\mathcal{A}^{*}(\mathcal{A}X^k-M).
 \label{eq:data_update}
\end{equation}
Here, $\mathcal{A}^{*}$ is the exact adjoint of $\mathcal{A}$ under the same boundary rule. We implement $\mathcal{A}$ with two successive pyramid downsampling operations and symmetric boundary handling. The learned step size is $\tau_k=(1.9/L_{\mathcal A})\sigma(\xi_k)$, where $L_{\mathcal A}=\|\mathcal A\|_2^2$ and $\sigma$ is the sigmoid function. The resulting image $Z^k$ is passed to the learned prior update.

\subsection{Learned Prior Update}
\label{sec:learned_prior}

The learned prior uses PAN and upsampled LR-MS information to refine $Z^k$. As shown in the middle row of Fig.~\ref{fig:lut_framework}, this update comprises candidate reconstruction, complex LUT correction, and adaptive residual fusion.

\noindent\textbf{Candidate Reconstruction.}\label{sec:candidate_reconstruction}
We first use a reconstruction network $G$ to predict a residual from $Z^k$, PAN, and upsampled LR-MS. Adding this residual to $Z^k$ produces the candidate image:
\begin{equation}
 R_G^k=G(P,U,Z^k),\qquad B^k=Z^k+R_G^k,
 \label{eq:candidate}
\end{equation}
where $R_G^k$ is the predicted reconstruction residual and $B^k$ is the candidate with $C$ spectral bands. $G$ uses convolutional layers and residual blocks~\cite{he2016resnet} shared across stages.

We construct the LUT queries from $B^k$ after applying $R_G^k$. They therefore describe the current candidate, including details changed by $G$. The LUT can then adjust existing candidate components according to their remaining differences from PAN. The resulting correction is applied to this same candidate. Using the candidate, PAN, and upsampled LR-MS, the complex LUT correction module computes a real-valued residual $R_T^k$. Sec.~\ref{sec:lut_correction} describes this process. Fusion weights determine how much residual to add at each pixel and band.

\noindent\textbf{Adaptive Residual Fusion.}\label{sec:adaptive_fusion}
The required correction varies with the candidate content and the available PAN information. The fusion network $H_\psi$ uses the candidate, source images, and both residuals to predict
\begin{equation}
 W^k=\sigma\!\left(H_\psi([B^k,U,P,R_G^k,R_T^k])+\beta_k\right),
 \label{eq:adaptive_weights}
\end{equation}
where brackets denote channel concatenation and $W^k\in(0,1)^{H\times W\times C}$. The network $H_\psi$, denoted by $H$ in Fig.~\ref{fig:lut_framework}, produces $C$ weight maps using a $3\times3$ convolution, ReLU, and a $1\times1$ convolution. Its parameters are shared across stages, with a learned scalar bias $\beta_k$ for each stage. We apply these weights to the LUT residual and update the candidate:
\begin{equation}
 X^{k+1}=B^k+W^k\odot R_T^k.
 \label{eq:stage_output}
\end{equation}
The inputs $R_G^k$ and $R_T^k$ allow the fusion network to use both the reconstruction residual and the LUT correction when predicting $W^k$. A weight near zero keeps the candidate nearly unchanged at that pixel and band, while a larger weight applies more of the LUT residual.

The complex coefficients and fusion weights act at different points in this update. The coefficients adjust individual Fourier components before synthesis. The weights then scale the image-domain residual after corrections from overlapping windows have been combined. Repeating the candidate reconstruction, LUT correction, and adaptive fusion for $K$ stages gives $\widehat X=X^K$.

\begin{algorithm}[t]
\caption{Euler-LUT reconstruction}
\label{alg:euler_lut}
\small
\begin{algorithmic}[1]
\Require PAN image $P$, LR-MS image $M$, number of stages $K$
\Ensure HR-MS reconstruction $\widehat X$
\State $U\gets\operatorname{Bicubic}(M)$; $X^0\gets U$
\State Compute and cache PAN coefficients $p_{r\omega}$
\For{$k=0,\ldots,K-1$}
    \State $Z^k\gets X^k-\tau_k\mathcal A^*(\mathcal A X^k-M)$
    \State $R_G^k\gets G(P,U,Z^k)$; $B^k\gets Z^k+R_G^k$
    \State Compute candidate coefficients $b^k_{rc\omega}$
    \State Construct $q^{k,\mathrm{base}}_{rc\omega}$ using Eq.~\eqref{eq:base_query}
    \State Predict and pool context offsets $o^k_{rc}$
    \State Refine queries $q^k_{rc\omega}$ using Eq.~\eqref{eq:context_query}
    \State Retrieve $(s^k_{rc\omega},t^k_{rc\omega})$ from the shared LUT
    \State $\Delta^k_{rc\omega}\gets(s^k_{rc\omega}-1)b^k_{rc\omega}
        +t^k_{rc\omega}p_{r\omega}$
    \State Apply conjugate completion and synthesize $R_T^k$
    \State Compute $W^k$ using Eq.~\eqref{eq:adaptive_weights}
    \State $X^{k+1}\gets B^k+W^k\odot R_T^k$
\EndFor
\State \Return $\widehat X\gets X^K$
\end{algorithmic}
\end{algorithm}

\subsection{Complex LUT Correction}
\label{sec:lut_correction}

To compute $R_T^k$, we first construct and refine queries from the candidate, PAN, and LR-MS information. The shared LUT then returns two complex coefficients for adjusting candidate and PAN components. Finally, we synthesize their correction into a real-valued residual. The bottom row of Fig.~\ref{fig:lut_framework} shows this process.

\noindent\textbf{Context-Guided Query Refinement.}\label{sec:query}
To describe local relationships between the candidate and PAN, we first compute their Fourier coefficients. Let $r$ index an analysis window, $c$ a spectral band, and $\omega$ a discrete frequency. Applying the same window $\varpi$ and an orthonormal Fourier transform gives
\begin{equation}
 p_{r\omega}=\mathcal F(\varpi\odot P_r)(\omega),\qquad
 b^k_{rc\omega}=\mathcal F(\varpi\odot B^k_{rc})(\omega).
 \label{eq:analysis}
\end{equation}
We cache the fixed PAN coefficients $p_{r\omega}$ and recompute $b^k_{rc\omega}$ for each updated candidate.

From these coefficients and the upsampled LR-MS image, we construct a base query with two magnitude coordinates, a spectral coordinate, and a relative phase coordinate:
\begin{equation}
 q^{k,\mathrm{base}}_{rc\omega}
 =\left[m^P_{r\omega},m^{B,k}_{rc\omega},\nu_{rc},\theta^k_{rc\omega}\right].
 \label{eq:base_query}
\end{equation}
The first two coordinates describe the PAN and candidate magnitudes. We compute them by normalizing the log magnitudes:
\begin{equation}
\begin{aligned}
 m^P_{r\omega}&=\mathcal N_P\!\left(\log(|p_{r\omega}|+\epsilon)\right),\\
 m^{B,k}_{rc\omega}&=\mathcal N_B\!\left(\log(|b^k_{rc\omega}|+\epsilon)\right).
\end{aligned}
\label{eq:magnitude_coordinates}
\end{equation}
The normalization functions use fixed statistics from the training inputs and clip their outputs to $[0,1]$. To include spectral information, we compute the third coordinate from the relative band intensity in $U$:
\begin{equation}
 \nu_{rc}=\frac{\max(\mu_{rc},0)+\epsilon}
 {\sum_{d=1}^{C}\max(\mu_{rd},0)+C\epsilon},
 \qquad \mu_{rc}=\operatorname{mean}(U_{rc}).
 \label{eq:spectral_coordinate}
\end{equation}
The fourth coordinate describes the phase difference between the corresponding PAN and candidate components:
\begin{equation}
 \theta^k_{rc\omega}=\arg\!\left(p_{r\omega}\overline{b^k_{rc\omega}}\right)
 \bmod 2\pi.
 \label{eq:relative_phase}
\end{equation}
Here, $\overline{b^k_{rc\omega}}$ denotes the complex conjugate
of the candidate Fourier coefficient $b^k_{rc\omega}$,
obtained by keeping its real part unchanged and reversing
the sign of its imaginary part. If either magnitude falls below the numerical threshold, we set the phase coordinate to zero.

To include neighboring image content in the query, the context adapter $C_\eta$ predicts offsets without increasing the LUT dimension. For each band, a $3\times3$ convolution, ReLU, and a $1\times1$ convolution map $[P,B_c^k,U_c]$ to four spatial offset maps. We average these maps within each window using nonnegative weights that sum to one, obtaining $o^k_{rc}\in\mathbb R^4$. We refine the base query as
\begin{equation}
 q^k_{rc\omega}=\mathcal V\!\left(
 q^{k,\mathrm{base}}_{rc\omega}+d\odot\tanh(o^k_{rc})\right),
 \label{eq:context_query}
\end{equation}
where $d\in\mathbb R^4$ gives the grid spacing along each axis. The first three spacings use normalized coordinates, and the phase spacing uses radians. The operator $\mathcal V$ clips the first three coordinates to $[0,1]$ and wraps the phase to $[0,2\pi)$. The bounded offset changes each coordinate by at most one grid spacing, keeping the refinement local to the base query.

Frequencies in the same window and band share a context offset, but their base queries differ with their magnitudes and relative phases. They can therefore retrieve different coefficients after refinement. The adapter parameters are shared across bands and stages. As the candidate changes, both its base queries and learned offsets can change, allowing each stage to retrieve coefficients suited to its current reconstruction from the same table.

\noindent\textbf{Dual-Coefficient Complex Lookup.}\label{sec:complex_lookup}
Each LUT entry stores two complex values, $s_j$ for candidate adjustment and $t_j$ for PAN integration. The refined query determines which entries to retrieve. For a query $q$, four-dimensional multilinear interpolation gives
\begin{equation}
 s(q)=\sum_{j\in\mathcal N(q)}\lambda_j(q)s_j,\qquad
 t(q)=\sum_{j\in\mathcal N(q)}\lambda_j(q)t_j,
 \label{eq:dual_lookup}
\end{equation}
where $\mathcal N(q)$ contains the $16$ neighboring vertices. Both coefficients use the same indices and interpolation weights.

We use $n$ uniformly spaced nodes along each axis. The first three query coordinates lie in $[0,1]$, and the phase coordinate lies in $[0,2\pi)$. Selecting two neighboring nodes on each axis gives the $2^4=16$ vertices in Eq.~\eqref{eq:dual_lookup}. Let $u_d\in[0,1]$ denote the relative query position between the two nodes on axis $d$. A binary vector $\boldsymbol e\in\{0,1\}^4$ selects the lower or upper node on each axis, with interpolation weight
\begin{equation}
 \lambda_{\boldsymbol e}(q)
 =\prod_{d=1}^{4}\bigl[e_d u_d+(1-e_d)(1-u_d)\bigr].
 \label{eq:multilinear_weights}
\end{equation}
These weights are nonnegative and sum to one. At an endpoint of a nonperiodic axis, interpolation uses the adjacent boundary cell, with $u_d=0$ or $1$.

The phase axis uses periodic indexing so that queries near zero and $2\pi$ access adjacent entries. Its nodes are spaced by $2\pi/n$, without duplicating $2\pi$. For phase $q_4$, let $g=nq_4/(2\pi)$. The neighboring indices are $\lfloor g\rfloor$ and $(\lfloor g\rfloor+1)\bmod n$, with $u_4=g-\lfloor g\rfloor$. Queries near $2\pi$ thus interpolate between the last and first nodes, keeping the retrieved coefficients continuous across the phase boundary.

\begin{table*}[t]
    \centering

    \begingroup
    \small
    \setlength{\tabcolsep}{3pt}
    \setlength{\arrayrulewidth}{0.4pt}
    \setlength{\doublerulesep}{1.5pt}
    \renewcommand{\arraystretch}{1.05}

    \begin{tabularx}{\textwidth}{
        l|c|
        *{5}{>{\centering\arraybackslash}X}|
        *{3}{>{\centering\arraybackslash}X}
    }
        \hline\hline
        \multirow{2}{*}{Method}
        & \multirow{2}{*}{Params (K)}
        & \multicolumn{5}{c|}{Reduced Resolution}
        & \multicolumn{3}{c}{Full Resolution} \\
        & & PSNR & SSIM & $Q_{8}$ & SAM & ERGAS
        & $D_\lambda$ & $D_s$ & QNR \\
        \hline

        \rowcolor{traditionalbg}
        SFIM~\cite{liu2000smoothing}
        & --
        & 21.415 & 0.542 & 0.453 & 0.115 & 8.855
        & \textbf{0.009} & 0.106 & 0.885 \\

        \rowcolor{traditionalbg}
        Wavelet~\cite{king2001wavelet}
        & --
        & 21.446 & 0.566 & 0.527 & 0.150 & 9.155
        & 0.055 & 0.133 & 0.819 \\

        \rowcolor{traditionalbg}
        IHS~\cite{tu2001ihs}
        & --
        & 22.345 & 0.613 & 0.571 & 0.571 & 7.944
        & 0.018 & 0.122 & 0.862 \\

        \rowcolor{learningbg}
        SRPPNN~\cite{cai2020super}
        & 1722.6
        & 31.538 & 0.947 & 0.941 & 0.067 & 2.850
        & 0.040 & 0.045 & 0.918 \\

        \rowcolor{learningbg}
        GPPNN~\cite{xu2021gppnn}
        & 238.6
        & 31.698 & 0.951 & 0.945 & 0.065 & 2.811
        & 0.020 & 0.048 & 0.933 \\

        \rowcolor{learningbg}
        MDCUN~\cite{yang2022mdcun}
        & 1350.3
        & 31.993 & 0.953 & 0.948 & 0.063 & 2.703
        & 0.075 & 0.167 & 0.771 \\

        \rowcolor{learningbg}
        Panformer~\cite{zhou2022panformer}
        & 1532.8
        & 31.134 & 0.944 & 0.938 & 0.067 & 2.962
        & 0.021 & 0.044 & 0.936 \\

        \rowcolor{learningbg}
        LGTEUN~\cite{li2023lgteun}
        & 540.0
        & 32.079 & 0.954 & 0.949 & 0.061 & 2.663
        & 0.017 & \underline{0.033} & 0.945 \\

        \rowcolor{learningbg}
        WINet~\cite{zhang2024pan}
        & 2175.9
        & 32.260 & 0.955 & 0.950 & 0.062 & 2.624
        & 0.019 & 0.040 & 0.942 \\

        \rowcolor{learningbg}
        Pan-Mamba~\cite{he2025pan}
        & 580.8
        & \underline{32.468}
        & \underline{0.956}
        & \underline{0.951}
        & \underline{0.060}
        & \underline{2.553}
        & 0.017
        & 0.035
        & \underline{0.948} \\

        \rowcolor{learningbg}
        Pan-LUT~\cite{cai2025panlut}
        & 662.7
        & 29.080 & 0.921 & 0.943 & 0.069 & 3.580
        & 0.020 & 0.067 & 0.914 \\

        \rowcolor{oursbg}
        Euler-LUT (ours)
        & 148.7
        & \textbf{32.520}
        & \textbf{0.957}
        & \textbf{0.953}
        & \textbf{0.059}
        & \textbf{2.540}
        & \underline{0.014}
        & \textbf{0.029}
        & \textbf{0.957} \\

        \hline
        Ideal value
        & --
        & $\infty$ & 1 & 1 & 0 & 0
        & 0 & 0 & 1 \\
        \hline\hline
    \end{tabularx}
    \endgroup
        \caption{Quantitative comparison on WV3 at reduced and full
    resolutions. SAM is reported in radians. Parameter counts
    are reported in thousands (K). The best and second-best
    results are highlighted in bold and underlined, respectively.}

    \label{tab:comparison_wv3}
\end{table*}

\begin{table*}[t]
    \centering

    \begingroup
    \small
    \setlength{\tabcolsep}{4pt}
    \setlength{\arrayrulewidth}{0.4pt}
    \setlength{\doublerulesep}{1.5pt}
    \renewcommand{\arraystretch}{1.05}

    \begin{tabularx}{\textwidth}{
        l|
        *{4}{>{\centering\arraybackslash}X}|
        *{4}{>{\centering\arraybackslash}X}
    }
        \hline\hline
        \multirow{2}{*}{Method}
        & \multicolumn{4}{c|}{Reduced Resolution-GF2}
        & \multicolumn{4}{c}{Reduced Resolution-WV2} \\
        & PSNR & SAM & ERGAS & $Q_{4}$
        & PSNR & SAM & ERGAS & $Q_{4}$ \\
        \hline

        \rowcolor{traditionalbg}
        SFIM~\cite{liu2000smoothing}
        & 34.772 & 0.066 & 4.207 & 0.458
        & 32.633 & 0.060 & 3.192 & 0.515 \\

        \rowcolor{traditionalbg}
        Wavelet~\cite{king2001wavelet}
        & 33.921 & 0.070 & 4.645 & 0.403
        & 32.199 & 0.064 & 3.380 & 0.458 \\

        \rowcolor{traditionalbg}
        IHS~\cite{tu2001ihs}
        & 35.232 & 0.066 & 3.991 & 0.522
        & 32.825 & 0.064 & 3.059 & 0.531 \\

        \rowcolor{learningbg}
        SRPPNN~\cite{cai2020super}
        & 45.562 & 0.026 & 1.233 & 0.893
        & 42.420 & \underline{0.021} & 0.957 & 0.837 \\

        \rowcolor{learningbg}
        GPPNN~\cite{xu2021gppnn}
        & 43.598 & 0.033 & 1.522 & 0.866
        & 40.509 & 0.028 & 1.206 & 0.801 \\

        \rowcolor{learningbg}
        MDCUN~\cite{yang2022mdcun}
        & 45.479 & 0.026 & 1.235 & 0.891
        & 42.322 & 0.022 & 0.962 & 0.837 \\

        \rowcolor{learningbg}
        Panformer~\cite{zhou2022panformer}
        & 45.130 & 0.026 & 1.293 & 0.886
        & 41.579 & 0.024 & 1.050 & 0.825 \\

        \rowcolor{learningbg}
        LGTEUN~\cite{li2023lgteun}
        & \underline{45.954} & 0.025 & 1.171 & \textbf{0.899}
        & \underline{42.543}
        & \underline{0.021}
        & \underline{0.941}
        & \underline{0.838} \\

        \rowcolor{learningbg}
        WINet~\cite{zhang2024pan}
        & \underline{45.954}
        & \underline{0.024}
        & \underline{1.168}
        & \textbf{0.899}
        & 42.408 & 0.022 & 0.957 & 0.837 \\

        \rowcolor{learningbg}
        Pan-Mamba~\cite{he2025pan}
        & 45.250 & 0.026 & 1.269 & 0.887
        & 42.393 & \underline{0.021} & 0.956 & 0.836 \\

        \rowcolor{learningbg}
        Pan-LUT~\cite{cai2025panlut}
        & 38.338 & 0.053 & 2.768 & 0.837
        & 35.456 & 0.036 & 1.817 & 0.828 \\

        \rowcolor{oursbg}
        Euler-LUT (ours)
        & \textbf{46.278}
        & \textbf{0.023}
        & \textbf{1.151}
        & \underline{0.897}
        & \textbf{42.636}
        & \textbf{0.019}
        & \textbf{0.934}
        & \textbf{0.845} \\

        \hline
        Ideal value
        & $\infty$ & 0 & 0 & 1
        & $\infty$ & 0 & 0 & 1 \\
        \hline\hline
    \end{tabularx}
    \endgroup
        \caption{Quantitative comparison on GF2 and WV2 at reduced
    resolution. SAM is reported in radians. The best and
    second-best results are highlighted in bold and underlined,
    respectively.}
    \label{tab:comparison_gf2_wv2}

\end{table*}

With these weights, we interpolate the real and imaginary parts of each entry separately. For the candidate coefficient,
\begin{equation}
\begin{aligned}
 \operatorname{Re}s(q)&=\sum_{j\in\mathcal N(q)}\lambda_j(q)\operatorname{Re}s_j,\\
 \operatorname{Im}s(q)&=\sum_{j\in\mathcal N(q)}\lambda_j(q)\operatorname{Im}s_j.
\end{aligned}
\label{eq:complex_plane_interpolation}
\end{equation}
We compute $t(q)$ in the same way. Periodic indexing handles the phase query boundary, while interpolation in the complex plane combines output coefficients without averaging their angles. The LUT is shared across spectral bands and stages; the queries determine which coefficients each candidate and band retrieves.

For the refined query $q^k_{rc\omega}$, let $s^k_{rc\omega}=s(q^k_{rc\omega})$ and $t^k_{rc\omega}=t(q^k_{rc\omega})$. We apply these coefficients to the candidate and PAN components, respectively, and add the results:
\begin{equation}
 \widetilde b^k_{rc\omega}
 =s^k_{rc\omega}b^k_{rc\omega}
 +t^k_{rc\omega}p_{r\omega}.
 \label{eq:adjusted_component}
\end{equation}
Writing $s=a_s e^{i\phi_s}$ and $t=a_t e^{i\phi_t}$ shows that each coefficient scales its input magnitude and rotates its phase. Subtracting the original candidate component from the adjusted component gives the residual correction:
\begin{equation}
 \Delta^k_{rc\omega}
 =(s^k_{rc\omega}-1)b^k_{rc\omega}
 +t^k_{rc\omega}p_{r\omega}.
 \label{eq:complex_correction}
\end{equation}
Here, $s$ determines how the candidate component is preserved or changed, and $t$ adjusts the PAN component added to it. Setting $s=1$ and $t=0$ leaves the candidate unchanged. No fixed frequency-dependent weight is applied to this correction.

This formulation separates candidate refinement from PAN integration. With $s=1$, the candidate correction vanishes and the update only adds the adjusted PAN component. Learning $s$ also allows the LUT to correct errors already present in the candidate. If both coefficients are restricted to signed real values, they only scale magnitudes or reverse signs. Complex coefficients also permit phase rotations other than zero or $\pi$. We compare these coefficient variants in the ablation study.

\begin{figure*}[t]
    \centering
    \includegraphics[width=\textwidth]
    {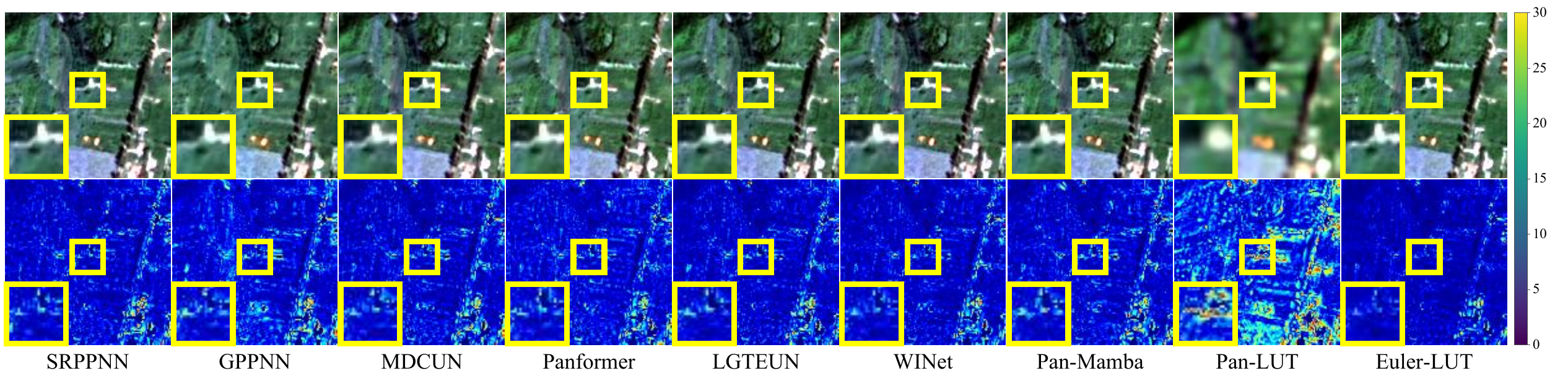}
    \caption{Visual comparison on GF2 at reduced resolution.
    The top row shows reconstructed images, and the bottom row
    shows error maps. Yellow boxes indicate the regions shown in the enlarged insets.}
    \label{fig:gf2_rr}
\end{figure*}

\begin{figure*}[t]
    \centering
    \includegraphics[width=\textwidth]
    {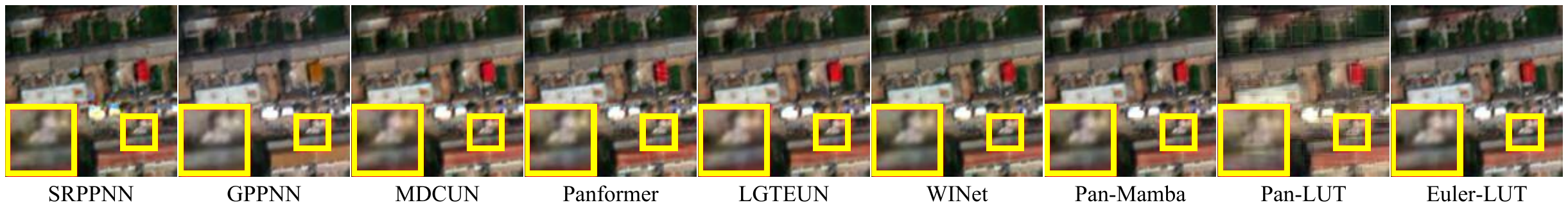}
    \caption{Visual comparison on GF2 at full resolution.
    Yellow boxes indicate the regions shown in the enlarged insets.}
    \label{fig:gf2_fr}
\end{figure*}

\begin{figure*}[h]
    \centering
    \includegraphics[width=\textwidth]
    {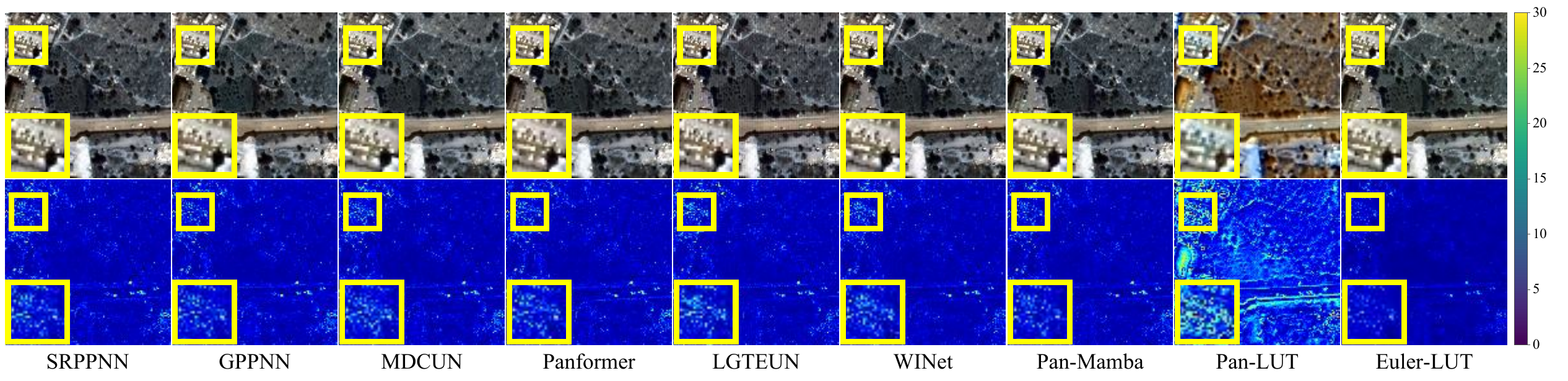}
    \caption{Visual comparison on WV3 at reduced resolution.
    The top row shows reconstructed images, and the bottom row
    shows error maps. Yellow boxes indicate the regions shown
    in the enlarged insets.}
    \label{fig:wv3_rr}
\end{figure*}

\begin{figure*}[h]
    \centering
    \includegraphics[width=\textwidth]
    {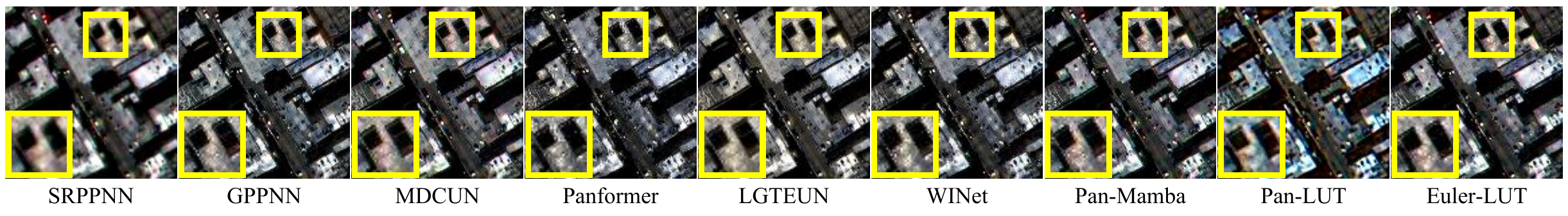}
    \caption{Visual comparison on WV3 at full resolution.
    Yellow boxes indicate the regions shown in the enlarged insets.}
    \label{fig:wv3_fr}
\end{figure*}

To limit the amplification introduced by either coefficient, we parameterize the table entries before interpolation as
\begin{equation}
\begin{aligned}
 s_j&=a_{\max}\frac{v_{j,1}+iv_{j,2}}
 {\sqrt{1+v_{j,1}^2+v_{j,2}^2}},\\
 t_j&=a_{\max}\sigma(\alpha_j)e^{i\varphi_j}.
\end{aligned}
\label{eq:bounded_entries}
\end{equation}
All entry parameters are real-valued, and we set $a_{\max}=16$. Since the interpolation weights are nonnegative and sum to one, the retrieved coefficients also satisfy $|s(q)|,|t(q)|\leq a_{\max}$. These bounds limit the gain of each multiplication. With $n$ nodes per axis, the table contains $4n^4$ trainable scalars, independent of the number of spectral bands.

\noindent\textbf{Real-Valued Synthesis.}\label{sec:real_synthesis}
To obtain a real-valued image residual for fusion, we first impose conjugate symmetry. For each non-self-conjugate frequency pair, we evaluate the correction at one frequency and set $\Delta(-\omega)=\overline{\Delta(\omega)}$. Residual coefficients at self-conjugate frequencies are set to zero. The completed spectrum therefore has a real-valued inverse transform. We then apply the inverse Fourier transform and combine the window residuals by overlap-add~\cite{griffin1984signal}, using the same window for synthesis:
\begin{equation}
 R^k_{T,c}=
 \frac{\sum_r\mathcal E_r\!\left[\varpi\odot\mathcal F^{-1}(\Delta^k_{rc})\right]}
 {\sum_r\mathcal E_r[\varpi^2]},
 \label{eq:residual_synthesis}
\end{equation}
where $\mathcal E_r$ places each window at its image location and division is element-wise. The  positive denominator normalizes the overlapping window contributions at each pixel. The resulting residual $R_T^k$ enters the adaptive fusion update.

\noindent\textbf{Learning.}
We jointly train all learnable parameters using HR-MS
ground truth with
\begin{equation}
\mathcal L
=
\mathcal L_{\mathrm{MAE}}(\widehat X,X^{\mathrm{GT}})
+
\frac{0.05}{\pi}
\mathcal L_{\mathrm{SAM}}(\widehat X,X^{\mathrm{GT}}),
\label{eq:training_loss}
\end{equation}
where $\widehat X=X^K$.
MAE measures pixel-wise reconstruction errors against the ground truth, while SAM measures spectral differences.
Algorithm~\ref{alg:euler_lut} summarizes the reconstruction process.

\section{Experiments}
\label{sec:experiments}

\subsection{Experimental Settings}
\label{sec:experimental_settings}

\noindent\textbf{Datasets and Metrics.}
We evaluate Euler-LUT on the GaoFen-2 (GF2), WorldView-2 (WV2), and WorldView-3 (WV3) benchmark datasets provided by LGTEUN~\cite{li2023lgteun}, following their original training and test splits.
The GF2 and WV2 datasets contain four spectral bands, while WV3 contains eight.
Reduced-resolution samples are generated following Wald's protocol~\cite{wald1997fusion} with a scale factor of four.
Each sample contains a $32\times32$ LR-MS patch, a $128\times128$ PAN patch, and the corresponding HR-MS ground truth.
We assess reconstruction quality using five reference-based metrics, including PSNR~\cite{hore2010image}, SSIM~\cite{wang2004image}, $Q_{2^n}$~\cite{garzelli2009hypercomplex} with $Q_4$ for four-band images and $Q_8$ for eight-band images, SAM~\cite{yuhas1992discrimination}, and ERGAS~\cite{alparone2007comparison}.
SAM is reported in radians.
Full-resolution performance is evaluated using the spectral distortion index $D_\lambda$, spatial distortion index $D_s$, and QNR~\cite{alparone2008multispectral}.

\noindent\textbf{Implementation Details.}
Our method is implemented in PyTorch~\cite{paszke2019pytorch} and runs on an
NVIDIA GeForce RTX 4090 GPU.
We use Adam~\cite{kingma2015adam} with momentum coefficients of 0.9 and 0.999
and a batch size of 4.
The learning rate follows a cosine schedule from
$10^{-3}$ to $10^{-5}$. The model is trained for 1000 epochs on GF2 and WV2,
while training on WV3 lasts 1300 epochs.
The network uses three unfolding stages, and the training loss combines mean absolute error with
a spectral angle loss normalized by $\pi$,
weighted by 0.05.

\noindent\textbf{Baselines.}
We compare Euler-LUT with three traditional methods and eight learning-based methods.
The traditional methods include SFIM~\cite{liu2000smoothing}, Wavelet~\cite{king2001wavelet}, and IHS~\cite{tu2001ihs}.
The learning-based methods include SRPPNN~\cite{cai2020super}, GPPNN~\cite{xu2021gppnn}, MDCUN~\cite{yang2022mdcun}, Panformer~\cite{zhou2022panformer}, LGTEUN~\cite{li2023lgteun}, WINet~\cite{zhang2024pan}, Pan-Mamba~\cite{he2025pan}, and Pan-LUT~\cite{cai2025panlut}. For a fair comparison, all learning-based
competitors are retrained and evaluated on our benchmark datasets using the configurations specified
in their original papers. 

\subsection{Comparison with State-of-the-Art Methods}
\label{sec:sota_comparison}

\noindent\textbf{Evaluation at Reduced Resolution.}
We first evaluate the reconstructed HR-MS images against
the ground truth.
As shown in Tab.~\ref{tab:comparison_wv3}
and Tab.~\ref{tab:comparison_gf2_wv2}, Euler-LUT achieves
the best results across all reported reference-based
metrics on WV3 and WV2.
On GF2, it obtains the highest PSNR and the lowest SAM
and ERGAS, while ranking second in $Q_{4}$.
The PSNR gains over the strongest competing results are
0.324, 0.093, and 0.052 dB on GF2, WV2, and WV3,
respectively.
Compared with Pan-LUT, Euler-LUT improves PSNR by
7.940, 7.180, and 3.440 dB on these datasets,
with lower SAM and ERGAS.
This comparison shows that the proposed integration
of complex lookup and unfolding achieves higher
reconstruction accuracy with fewer parameters.
Fig.~\ref{fig:gf2_rr} presents reconstructed images
and corresponding error maps on GF2.
Euler-LUT preserves the building boundaries in the
enlarged region and shows lower error responses
around the highlighted structures.
The WV3 comparison in Fig.~\ref{fig:wv3_rr} further
shows the reconstruction of fine rooftop details.
Compared with Pan-LUT, Euler-LUT preserves these
structures with less color distortion and shows
weaker error responses in the enlarged region.

\noindent\textbf{Evaluation at Full Resolution.}
We further evaluate Euler-LUT on full-resolution
images without HR-MS ground truth.
As reported in Tab.~\ref{tab:comparison_wv3},
Euler-LUT achieves the highest QNR of 0.957 and
the lowest spatial distortion $D_s$ of 0.029 on WV3.
Its spectral distortion $D_\lambda$ is 0.014,
ranking second among the compared methods.
Compared with Pan-LUT, Euler-LUT reduces $D_\lambda$
from 0.020 to 0.014 and $D_s$ from 0.067 to 0.029,
while increasing QNR from 0.914 to 0.957.
These results indicate improved spatial and spectral
fidelity at full resolution.
Fig.~\ref{fig:gf2_fr} presents the visual comparison
on GF2.
Euler-LUT preserves building outlines and nearby
road structures in the enlarged region.
Fig.~\ref{fig:wv3_fr} extends this comparison to WV3,
where the enlarged region highlights rectangular
rooftop structures.
Euler-LUT maintains distinct boundaries between
the bright roof surfaces and dark openings,
while Pan-LUT shows more pronounced color shifts
around these structures.

\begin{table}[h]
    \centering
    \small
    \setlength{\tabcolsep}{3pt}
    \renewcommand{\arraystretch}{1.12}

    \resizebox{\columnwidth}{!}{%
    \begin{tabular}{c|ccc|cccc}
        \toprule
        \rowcolor[HTML]{EAF2FD}
        Config.
        & LUT
        & $C_{\mathrm{adj}}$
        & $C_{\mathrm{cplx}}$
        & PSNR$\uparrow$
        & SAM$\downarrow$
        & ERGAS$\downarrow$
        & $Q_{4}\uparrow$ \\
        \midrule
        I
        & $\times$ & $\times$ & $\times$
        & 45.622 & 0.027 & 1.268 & 0.886 \\

        II
        & $\checkmark$ & $\times$ & $\checkmark$
        & 45.886 & 0.025 & 1.214 & 0.891 \\

        III
        & $\checkmark$ & $\checkmark$ & $\times$
        & 46.042 & 0.024 & 1.186 & 0.894 \\
        \midrule
        Ours
        & $\checkmark$ & $\checkmark$ & $\checkmark$
        & \textbf{46.278}
        & \textbf{0.023}
        & \textbf{1.151}
        & \textbf{0.897} \\
        \bottomrule
    \end{tabular}%
    }
    \caption{Ablation study on complex LUT correction,
    candidate adjustment ($C_{\mathrm{adj}}$), and complex
    coefficients ($C_{\mathrm{cplx}}$) on GF2 at reduced
    resolution. Configurations I, II, and III omit LUT
    correction, use PAN-only adjustment ($s=1$), and use
    signed real-valued coefficients, respectively.
    The best results are highlighted in bold.}
    \label{tab:ablation_coefficients}
\end{table}

\noindent\textbf{Reconstruction Accuracy and Model Size.}
Tab.~\ref{tab:comparison_wv3} compares reconstruction
accuracy and parameter counts on WV3.
Euler-LUT achieves the highest PSNR of 32.520~dB with
148.7K parameters, the fewest among the compared
learning-based methods.
Compared with LGTEUN and MDCUN, it reduces parameter
counts by 72.5\% and 89.0\%, while improving PSNR by
0.441 and 0.527~dB, respectively.
It also exceeds Pan-Mamba by 0.052~dB with 74.4\%
fewer parameters.
Compared with Pan-LUT, Euler-LUT improves PSNR by
3.440~dB while reducing the parameter count by 77.6\%.
These results show that Euler-LUT combines a compact
model with accurate reconstruction.
Sharing the reconstruction network, context adapter,
complex LUT, and fusion network across stages allows
iterative refinement without duplicating their parameters.

\begin{figure}[t]
    \centering
    \includegraphics[width=\linewidth]{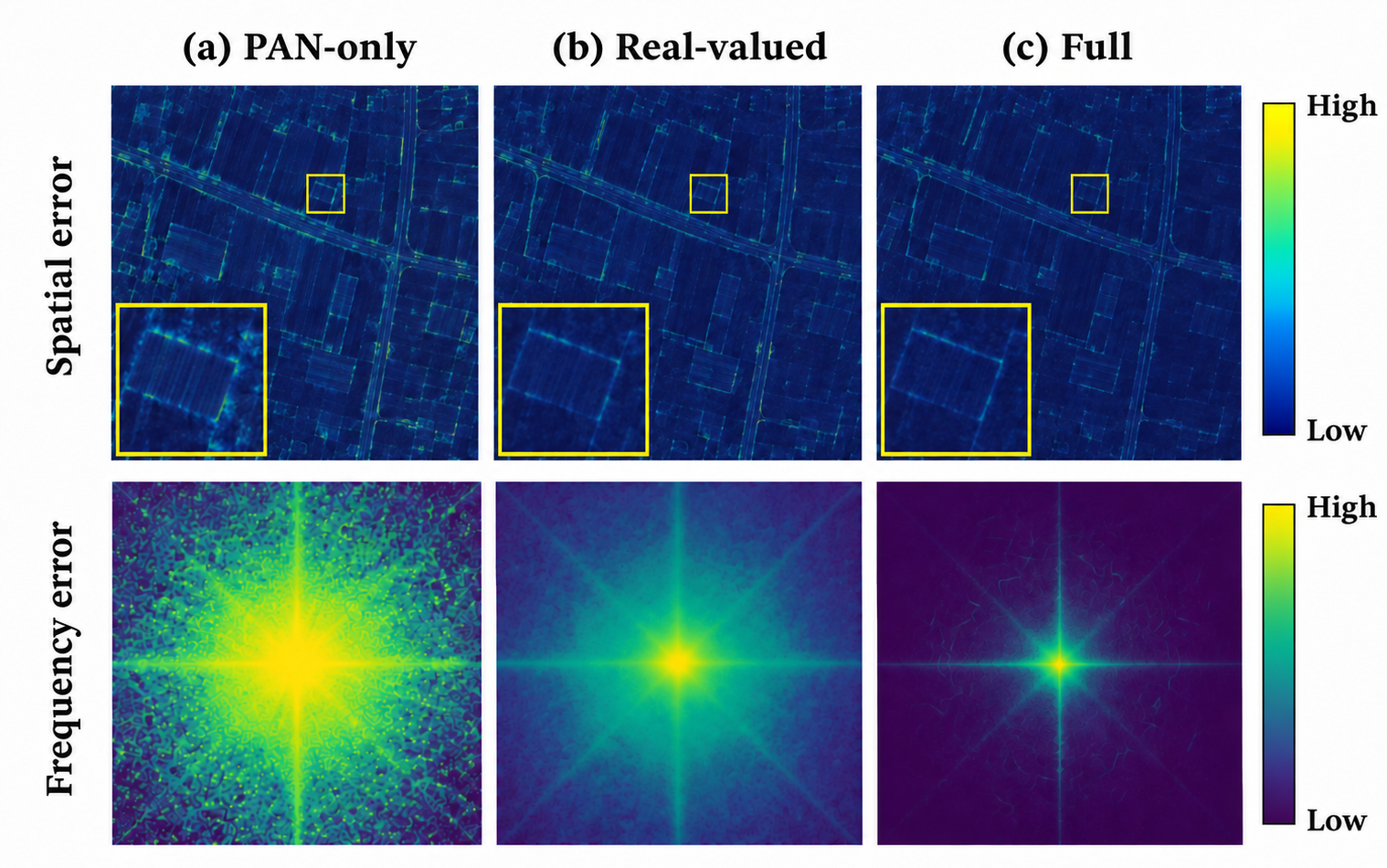}
    \vspace{-2mm}
    \caption{Comparison of coefficient designs.
    Columns show PAN-only, real-valued, and full complex-valued
    adjustment. Rows illustrate spatial and frequency errors.
    Yellow boxes indicate enlarged regions.}
    \label{fig:ablation_coefficients}
\end{figure}

\subsection{Ablation Experiments}
We conduct all ablation experiments on the GF2 dataset
to evaluate three components of Euler-LUT, including
complex LUT correction, candidate-dependent queries
with context offsets, and adaptive residual fusion.
All variants use the same training and evaluation settings.

\noindent\textbf{Ablation on Complex LUT Correction.}
We evaluate four configurations, including a baseline without LUT correction, PAN-only adjustment, joint adjustment with signed real coefficients, and the full complex-valued model.
As shown in Tab.~\ref{tab:ablation_coefficients}, the full model achieves the best results across all four metrics.
It improves PSNR by 0.656~dB over the baseline without LUT correction, with lower SAM and ERGAS and a higher $Q_{4}$ .
Compared with PAN-only and real-valued adjustment, it further improves PSNR by 0.392 and 0.236~dB, respectively.
These results support refining candidate details alongside PAN integration through complex coefficients.
As illustrated in Fig.~\ref{fig:ablation_coefficients}, the full model exhibits weaker spatial error responses along road and parcel boundaries (top row) and a more compact frequency error distribution across mid-to-high frequencies (bottom row), confirming improved recovery of both spatial structures and spectral components.

\begin{figure}[h]
    \centering
    \includegraphics[width=\linewidth]
    {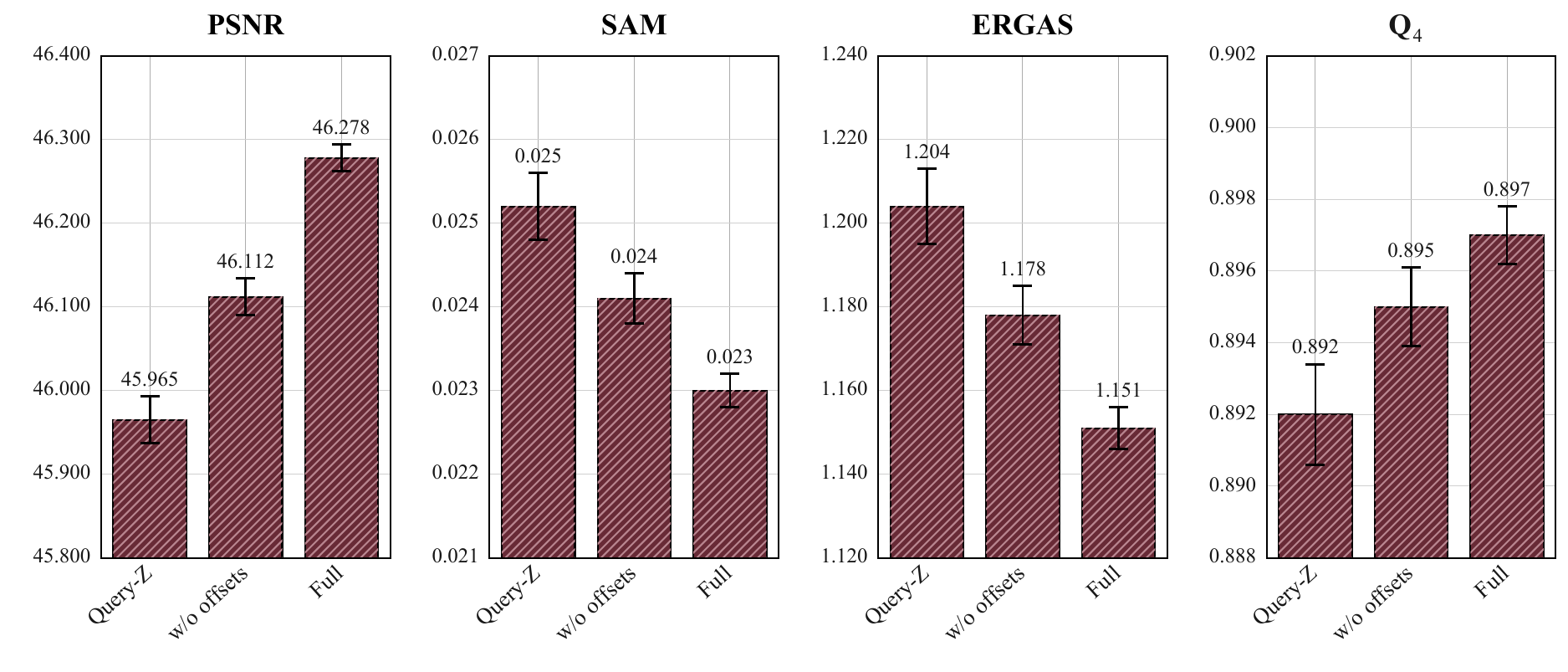}
    \caption{Ablation study on candidate-dependent queries
    and context offsets on GF2.
    Bars show the mean over three random seeds, and error
    bars indicate the sample standard deviation.}
    \label{fig:ablation_query}
\end{figure}

\noindent\textbf{Ablation on Query Construction.}
We evaluate candidate-dependent queries and learned context offsets through three variants.
Query-Z constructs queries from the data consistency output
$Z^k$ while retaining learned context offsets. The second uses the candidate image without context offsets, and the full model combines candidate-dependent queries with learned offsets.
As shown in Fig.~\ref{fig:ablation_query}, the variant without context offsets achieves a PSNR of
46.112~dB, compared with 45.965~dB for Query-Z.
Adding context offsets further improves PSNR to 46.278~dB and reduces SAM from 0.024 to 0.023.
ERGAS and $Q_{4}$ also improve with both designs.
These results suggest that the candidate image supplies useful information for coefficient retrieval, while learned context offsets further adapt the queries to local image content.

\begin{figure}[h]
    \centering
    \includegraphics[width=\linewidth]
    {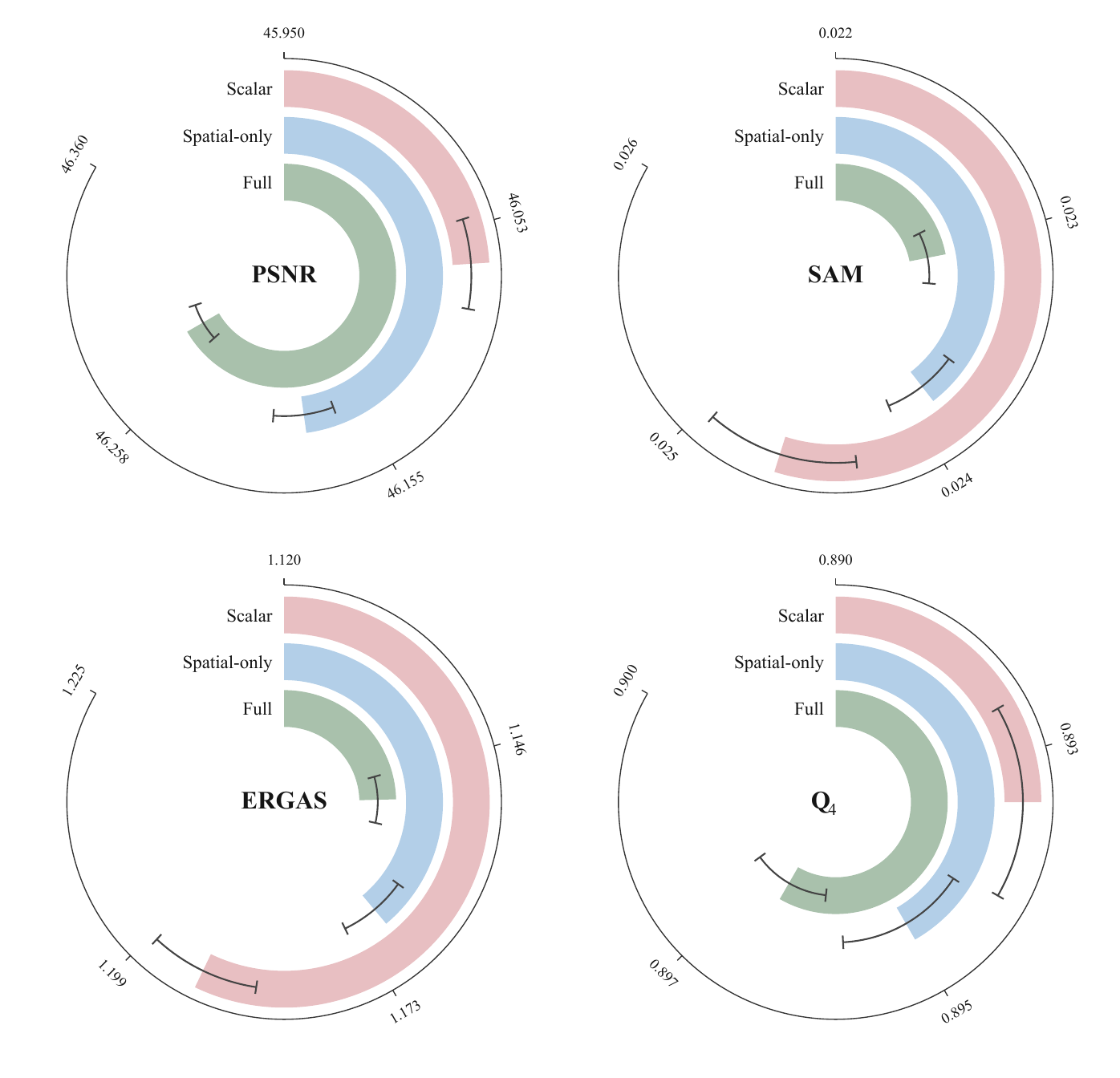}
    \caption{Ablation study on adaptive residual fusion.
Scalar uses one weight per stage; Spatial-only varies
weights by location; Full varies weights by location
and band. Arc endpoints and whiskers indicate means
and sample standard deviations over three random seeds.}
    \label{fig:ablation_fusion}
\end{figure}

\noindent\textbf{Ablation on Adaptive Residual Fusion.}
We compare three fusion schemes: a stage-wise scalar,
spatially varying weights shared across bands, and
the full spatially and spectrally adaptive weights.
All other components remain unchanged.
As shown in Fig.~\ref{fig:ablation_fusion}, adaptive fusion improves PSNR from 46.068 to 46.278~dB and reduces SAM from 0.025 to 0.023.
It also lowers ERGAS from 1.192 to 1.151 and increases $Q_{4}$ from 0.893 to 0.897. Compared with Spatial-only, Full further improves PSNR
by 0.093~dB and reduces ERGAS from 1.169 to 1.151.
These results support weighting LUT corrections according to location and band, allowing the refinement to adapt to image content beyond a shared stage-wise weight.

More experimental details and results are provided in the supplementary material. 

\section{Conclusion}
\label{sec:conclusion}
In this work, we propose Euler-LUT, a deep unfolding
network that learns explicit reconstruction adjustments
through a context-guided complex lookup table.
The network alternates between data consistency updates
and learned prior updates to reduce LR-MS reconstruction
errors and refine spatial details.
Within each stage, the LUT retrieves two sets of complex
coefficients to separately adjust candidate and PAN
components through magnitude scaling and phase rotation.
This design allows the update to revise existing details
as well as introduce PAN information.
Candidate-dependent queries with learned context offsets
allow the shared table to adapt to the evolving reconstruction.
The same entries are reused across stages and spectral
bands, while their selection and interpolation depend
on the current image content.
Periodic indexing and complex-plane interpolation handle
phase wrapping, while adaptive residual fusion adjusts
the correction at each location and spectral band.
Experiments on GF2, WV2, and WV3 demonstrate strong
reconstruction performance with fewer parameters than
the compared learning-based methods.
These results support complex lookup as an effective
learned prior for refining spatial details while preserving
spectral information in unfolded pansharpening. Future work will explore adapting the shared complex LUT
to different sensors and spatial resolutions.


{
    \small
    \bibliographystyle{ieeenat_fullname}
    \bibliography{main}
}


\end{document}